\documentclass[conference]{IEEEtran}
\usepackage{times}
\usepackage[numbers,sort&compress]{natbib}
\usepackage{amsmath,amssymb,graphicx,booktabs,xcolor}
\usepackage{tikz,pgfplots}
\usetikzlibrary{positioning,arrows.meta,calc}
\usepgfplotslibrary{groupplots}
\pgfplotsset{compat=1.18}
\usepackage{xurl}
\usepackage[bookmarks=true]{hyperref}
\hypersetup{pdfauthor={},pdftitle={LRTI: Latent Real-Time Iteration for Per-Step Feedback in World-Model Planning},hidelinks}
\newcommand{\R}{\mathbb{R}}

\usepackage{colortbl}
\usepackage{algorithm}
\usepackage[noend]{algpseudocode}
\algrenewcommand\algorithmiccomment[1]{\hfill{\color{black!60}\textit{#1}}}
\algrenewcommand\alglinenumber[1]{\scriptsize #1:}
\definecolor{sigup}{HTML}{0072B2}\definecolor{sigdown}{HTML}{D55E00}
\let\plainuparrow\uparrow\let\plaindownarrow\downarrow
\renewcommand{\uparrow}{\mathord{\textcolor{sigup}{\plainuparrow}}}\renewcommand{\downarrow}{\mathord{\textcolor{sigdown}{\plaindownarrow}}}
\begin{document}
\title{LRTI: Latent Real-Time Iteration for\\Per-Step Feedback in World-Model Planning}
\author{\IEEEauthorblockN{Miaomiao Dai$^{1}$, Yijie Liao$^{2}$, Siyuan Li$^{3}$, Ziyu Xu$^{3}$}
\IEEEauthorblockA{$^{1}$University of Pennsylvania\quad $^{2}$National University of Singapore\quad $^{3}$Carnegie Mellon University}}
\maketitle

\begin{abstract}
Searches with image world models are expensive, so many planners execute several actions between searches without visual feedback. We present latent real-time iteration (LRTI), an execution layer for frozen image world models that predict in action blocks. At every step between two searches, LRTI encodes the newest image and updates the remaining plan with one Gauss--Newton iteration, so later actions collect several corrections before they are executed. It uses only forward rollouts, without backpropagation or retraining, and attaches to existing planners. On LeWM's evaluation tasks in four simulated scenes, under action noise, pushes and a constant action bias, LRTI raises mean task success from 69\% to 83\%, averaged over five world models, ours and four public ones, each with one planner. With our model and planner it rises from 79\% to 91\%, against 87\% when the same correction is applied only every 5 steps (1 block). In this setting, a search every 25 steps with LRTI reaches 91.0\%, against 90.8\% for a shrinking-horizon search at every step with about 14 times as many model calls.

\end{abstract}

\section{Introduction}
\begin{figure}[t]
\centering
\includegraphics{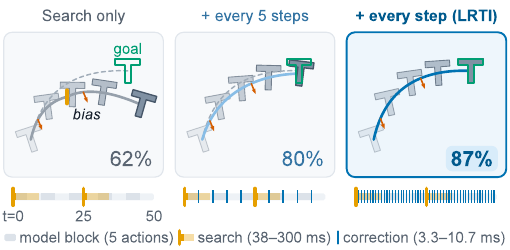}%
\caption{\textbf{Closing the loop between world-model searches} (sketch). Under a constant bias (one offset on every action, small arrows), a search-only plan gets no visual feedback between searches, a correction every 5 steps (1 block) comes late, and LRTI corrects at every step. Numbers: our planner's four-scene success under this bias. Dashed: path without bias. Strips: 50 steps of 33\,ms.}
\label{fig:method}
\end{figure}

\looseness=-1 World models now support planning from pixels on manipulation and navigation benchmarks~\cite{zhou2025dinowm,maes2026leworldmodel,sobal2025rewardfree,pariente2026bilinear}. Their searches are expensive, so a planner either executes several actions of its result before it searches again, or searches at every step~\cite{sobal2025rewardfree,assran2025vjepa}. In the first case the plan gets no visual feedback in between: when actions are noisy or the object is pushed, the remaining plan is not corrected until the next search (Fig.~\ref{fig:method}). In the second case each action waits for a full search or comes from an older image. We propose a cheap correction from each new image that needs neither a new search nor a new model.

\looseness=-1 Control theory has such corrections: feedback gains computed with the plan~\cite{li2004ilqr}, or real-time iteration (RTI), which performs one Newton-type iteration per sampling instant for the newest state estimate~\cite{diehl2005realtime}. An image world model allows such a correction too. It predicts from a short history of encoded images and advances a block of several actions at a time, but its prediction can start from a new image at any step. Yet in the receding-horizon evaluations of LeWM, Fast-LeWM and Fast-JEPA~\cite{maes2026leworldmodel,gao2026fast,zhang2026fastjepa}, the planner executes 25 actions between searches and uses no image in between to revise the remaining plan.

\looseness=-1 We present latent real-time iteration (LRTI), an execution layer for an existing planner and a frozen world model. At every step between searches it rebuilds the latent history from the newest image and the actions sent, restarts the model's prediction at the current step, and updates the remaining plan with one Gauss--Newton iteration adapted from an existing planner~\cite{pariente2026bilinear}. LRTI needs only forward passes of the frozen model. We thus have three rates: the model advances one block of five actions at a time, the search runs every 25 steps, and the correction runs at every step in between. One iteration per sampling instant follows RTI, and letting the actions of a block share one shift adapts move blocking~\cite{cagienard2007move,chen2019efficient}. We use one Gauss--Newton iteration per step and one shared shift per block in a new setting: between the sparse searches of an existing planner, on a frozen image world model that predicts in blocks, and without retraining.

\looseness=-1 In four simulated scenes we attach LRTI to the released LeWM, Fast-LeWM, DINO-WM and PLDM models with their planners (PLDM with the cross-entropy method, CEM) and, on our world models, to CEM, model predictive path integral control (MPPI) and our multi-start Gauss--Newton search (MS-GN, or GN-LRTI with LRTI). The hypotheses are:
\begin{itemize}
\item \textbf{H1, LRTI helps existing planners}: added to a planner and a frozen world model, with nothing else changed, it raises mean task success, with and without disturbances.
\item \textbf{H2, where the gain comes from}: from correcting at every step with the newest image. LRTI keeps each correction cheap with one shared shift per block and loses at most 5 points against one shift per action.
\item \textbf{H3, cheap feedback can take the place of expensive search}: under noise, pushes and a constant bias, a search every 25 steps with LRTI loses at most 5 points against a search at every step, with far fewer model calls.
\end{itemize}
\looseness=-1 If they hold, a planner can react to every image between searches cheaply. Our contributions are LRTI and these tests.

\section{Related Work}
\looseness=-1 \textit{Planning with world models.} DINO-WM, LeWM, Fast-LeWM and PLDM search with CEM, gradient descent or MPPI~\cite{zhou2025dinowm,maes2026leworldmodel,gao2026fast,sobal2025rewardfree}. Planners and controllers trained on frozen latent world models~\cite{huang2026leflow,bansal2026leplanner,sommer2026reinforced} move the search cost into training, and policies that output action chunks restore feedback inside a chunk with trained components~\cite{sendai2025observation,chen2026dreamchunk,wu2026dcdp}.

\looseness=-1 \textit{Feedback in model predictive control.} RTI has a feedback phase that uses the newly available state~\cite{diehl2005realtime}, and advanced-step NMPC corrects a solution computed for a predicted state when the actual state arrives~\cite{zavala2009advanced}. Closest to ours are Bilinear World Models (BWM)~\cite{pariente2026bilinear} and SLS$^2$~\cite{nath2026pixels}. BWM executes each sequence from its Gauss--Newton planner before planning again. LRTI runs a single Gauss--Newton iteration (Sec.~\ref{sec:gn}) at every step in between, from the newest image. SLS$^2$ runs an MPPI warm start and one RTI-SQP iteration at every control step, on a latent model trained for control that predicts one step at a time. LRTI, in contrast, trains no module, keeps the search sparse and uses frozen models that predict five steps at a time. From RTI we take the idea of one iteration per measurement, but not its guarantees.

\section{Problem and Method}
\label{sec:method}
\begin{figure*}[t]
\centering
\includegraphics[width=\textwidth]{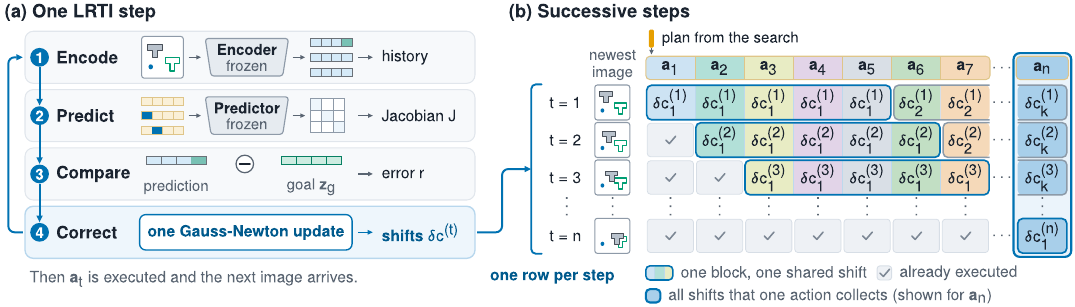}%
\caption{\textbf{LRTI at one control step} (a) and over successive steps (b). (a) The four operations of Sec.~\ref{sec:lrti} give one row of (b). Operation~2 rolls out the plan (top bar) and its shifted copies (bars below) in one batch. (b) Row $t$ shows step $t$: every remaining action receives the shift of its block of five actions (one outline per block), and the blocks start at action $t$. Each action (one colour) is executed with the sum of the shifts in its column (shown for $\mathbf a_n$, Eq.~\ref{eq:accum}).}
\label{fig:overview}
\end{figure*}
\looseness=-1 \textit{World-model planning.} An encoder maps the image at step $t$ to a latent, $\mathbf z_t=\mathrm{enc}_\theta(\mathbf o_t)$, and a predictor $\mathrm{pred}_\phi$ predicts future latents from the actions $\mathbf a_t\in\R^m$, one per step ($\theta$ and $\phi$ are the trained weights, $m$ is the action dimension, 5 in Cube and 2 otherwise). As in LeWM, one prediction covers a block of $b$ actions. It reads a short history $h_t$ of recent latents and actions instead of a single state, $\hat{\mathbf z}_{t+b}=\mathrm{pred}_\phi(h_t,\mathbf a_{t:t+b-1})$. A plan $\mathbf a=\mathbf a_{t:t+Hb-1}$ has $H$ blocks of $b$ actions each. As in LeWM's protocol~\cite{maes2026leworldmodel}, $b=5$ (a multi-step predictor~\cite{somalwar2026statistical}) and $H=5$ (25 steps). Our history holds the latents at steps $t-10$, $t-5$, $t$ and the two latest action blocks (before step 10 the first latent stands in for the missing ones). Rolled through the predictor from $h_t$, the plan gives one predicted latent $\hat{\mathbf z}_j$ after each block $j=1,\dots,H$ (step $t+jb$). With the latent of the goal image, $\mathbf z_g=\mathrm{enc}_\theta(\mathbf o_g)$, the plan costs
\begin{equation}
 \mathcal C(\mathbf a)=\tfrac12\sum_{j=1}^{H} w_j\,\|\hat{\mathbf z}_j-\mathbf z_g\|^2+\mathcal R(\mathbf a),
 \label{eq:objective}
\end{equation}
where $w_j$ weights block $j$ and $\mathcal R(\mathbf a)=\tfrac{\rho}{2}\|\mathbf a\|^2$ with $\rho=0.01$ penalizes the normalized actions. LeWM's planning cost keeps only the last block ($w_H=1$, all other weights $0$) and has no $\mathcal R$. Our cost also weights every earlier block by $\alpha$, chosen on training tasks (Sec.~\ref{sec:exp}).

\looseness=-1 \textit{Problem.} A search returns a plan of $Hb=25$ actions and runs again after a fixed interval, 25 steps for most planners here (Fig.~\ref{fig:plug}). At every step $t$ in between, given the newest image $\mathbf o_t$ and the history so far, we want new values for the remaining actions that lower the predicted goal error in~\eqref{eq:objective}. The encoder and the predictor stay frozen, only forward rollouts are used, and a step must cost a small fraction of a search.

\subsection{One Gauss--Newton iteration on a plan}
\label{sec:gn}
\looseness=-1 Our search MS-GN (Sec.~\ref{sec:planner}) and LRTI both use a damped Gauss--Newton step~\cite{nocedal2006numerical}. The residual $r(\mathbf a)$ lists the weighted differences between the predicted latents and the goal latent, so that the cost \eqref{eq:objective} is a sum of squares plus $\mathcal R$:
\begin{equation}
 r(\mathbf a)=\big(\sqrt{w_j}\,(\hat{\mathbf z}_j-\mathbf z_g)\big)_{j=1}^{H},\quad \mathcal C(\mathbf a)=\tfrac12\|r(\mathbf a)\|^2+\mathcal R(\mathbf a).
 \label{eq:residual}
\end{equation}
\textit{Unknowns: one shift per block.} Adapting move blocking for model predictive control~\cite{cagienard2007move} to the change of the plan, we give block $k$ a single shift $\delta c_k\in\R^m$, shared by its $b$ actions, instead of $bm$ separate changes. The plan changes by $B\,\delta c$, where $\delta c$ lists all shifts and the matrix $B$ copies $\delta c_k$ to the $b$ actions of block $k$ and scales it by $1/\sqrt b$, so that $\|B\,\delta c\|=\|\delta c\|$ for full blocks.

\looseness=-1 \textit{Update.} Gauss--Newton replaces the residual by its linear prediction around the current plan, $r(\mathbf a+B\,\delta c)\approx r(\mathbf a)+\mathbf J\,\delta c$ with $\mathbf J=\partial r/\partial\delta c$, the Jacobian of the residual. The cost of the shifted plan is then approximately
\begin{equation}
 \tfrac12\|r(\mathbf a)+\mathbf J\,\delta c\|^2+\tfrac{\rho}{2}\|\mathbf a+B\,\delta c\|^2,
 \label{eq:quadratic}
\end{equation}
which is quadratic in $\delta c$. Setting its gradient to zero gives $(\mathbf J^\top\mathbf J+\rho B^\top B)\,\delta c=-(\mathbf J^\top r(\mathbf a)+\rho B^\top\mathbf a)$. For full blocks $B^\top B$ is the identity matrix $I$. For a shorter last block we still use $\rho I$. Adding a damping of $10^{-4}I$ gives, with $\lambda=\rho+10^{-4}$,
\begin{equation}
 \delta c=-\big(\mathbf J^\top\mathbf J+\lambda I\big)^{-1}\big(\mathbf J^\top r(\mathbf a)+\rho B^\top\mathbf a\big).
 \label{eq:gnstep}
\end{equation}
The plan becomes $\mathbf a+\eta B\,\delta c$ with a step size $\eta\in\{1,\tfrac12,\tfrac14,\tfrac18\}$.

\looseness=-1 \textit{Jacobian by finite differences.} Column $i$ of $\mathbf J$ comes from one more rollout, in which unknown $i$ is raised by $\epsilon=10^{-3}$ (a shifted copy of the plan): $[r(\mathbf a+\epsilon B e_i)-r(\mathbf a)]/\epsilon$, with $e_i$ the $i$-th unit vector. A plan of $K$ blocks ($K=H$ in a search) has $mK$ unknowns. $\mathbf J$ therefore takes $mK+1$ rollouts, one of the plan itself and one per unknown, run as one batch.

\subsection{MS-GN: a search every 25 steps}
\label{sec:planner}
\looseness=-1 MS-GN is our search. It plays the role of CEM in LeWM. It builds on BWM's Gauss--Newton planner~\cite{pariente2026bilinear}, which refines one plan, optionally the best of up to 64 candidates. MS-GN refines several: it collects $S=16$ starts, 8 fixed ones (zero motion and 7 constant actions in different directions) and the 8 best samples of a CEM run on $\mathcal C$ (30 iterations of 300 samples), improves each by up to 5 Gauss--Newton iterations~\eqref{eq:gnstep} with the largest step size $\eta$ that lowers $\mathcal C$, and executes the refined plan of lowest cost after clipping.

\subsection{LRTI: a correction at every step}
\label{sec:lrti}
\looseness=-1 Between two searches, LRTI repeats four operations at every step $t$ (Fig.~\ref{fig:overview}), then executes $\mathbf a_t$.

\looseness=-1 \textit{1) Encode the newest image.} The newest image is encoded and the predictor's history is rebuilt around it: the latents at steps $t-2b$, $t-b$ and $t$ and the commanded actions in between, since the executed actions are not observed.

\looseness=-1 \textit{2) Predict a local Jacobian.} The plan shrinks instead of receding: LRTI regroups the actions that remain until the next search into $K$ blocks of $b$ actions that start at $t$ (row $t$ in Fig.~\ref{fig:overview}b). The predictor only advances whole blocks, so a shorter last block is filled with zero actions that stay fixed. The plan and its $mK$ shifted copies are rolled out from the rebuilt history in one batch, which gives $\mathbf J$.

\looseness=-1 \textit{3) Compare with the goal.} The rollout of the plan in operation~2 predicts one latent after each of the $K$ blocks. Their weighted differences from the goal latent form the residual $r$ of~\eqref{eq:residual}, with $w_K=1$ and $w_j=\alpha$ for $j<K$.

\looseness=-1 \textit{4) Correct with Gauss--Newton.} From $r$ and $\mathbf J$, the update \eqref{eq:gnstep} gives one shift per block, $\delta c^{(t)}_1,\dots,\delta c^{(t)}_K$. Each of the five plans $\mathbf a+\eta B\,\delta c^{(t)}$ with $\eta\in\{0,1,\tfrac12,\tfrac14,\tfrac18\}$ is clipped to the action bounds and rolled out, and the one with the lowest predicted goal error $\tfrac12\|r\|^2$ becomes the new plan, from which the next step starts. In all, a step costs $mK+6$ rollouts: $mK+1$ for $\mathbf J$, 5 for $\eta$.

\looseness=-1 \textit{The block shifts add up for each action.} At step $t+1$ the blocks start one step later and overlap those of step $t$, so an action collects one shift at every step before its execution (Fig.~\ref{fig:overview}b). Count the steps $t$ and the planned actions $\mathbf a_n$ from the first step after the most recent search. Leaving out the clipping that follows every update, the action sent is
\begin{equation}
 \mathbf a_n^{\mathrm{exec}} = \mathbf a_n + \frac{1}{\sqrt b}\sum_{t=1}^{n} \eta^{(t)}\,\delta c_{k(t)}^{(t)},\;\; k(t)=\Big\lceil\frac{n-t+1}{b}\Big\rceil,
 \label{eq:accum}
\end{equation}
where the block $k(t)$ contains action $n$ when the blocks start at step $t$, and $\eta^{(t)}$ is the step size kept at that step.

\looseness=-1 \textit{Plugging into other planners.} A public model keeps its encoder, predictor, history and planner, except that PLDM is planned as in LeWM's protocol, by CEM every 25 steps, not by the MPPI of its paper (by default at every step). Their planners score only the last block, so their residual $r$ is the last predicted latent minus the goal. One constant per model and scene scales their latents so that, on training images, their median per-coordinate standard deviation equals ours, which puts their goal error on our scale. Shifted actions are not clipped: their excess beyond the bounds, in physical units, is appended to $r$. For them, $\lambda=1.01$ and $\epsilon=10^{-2}$ replace our values. %

\begin{figure*}[t]
\centering
\includegraphics[width=\textwidth]{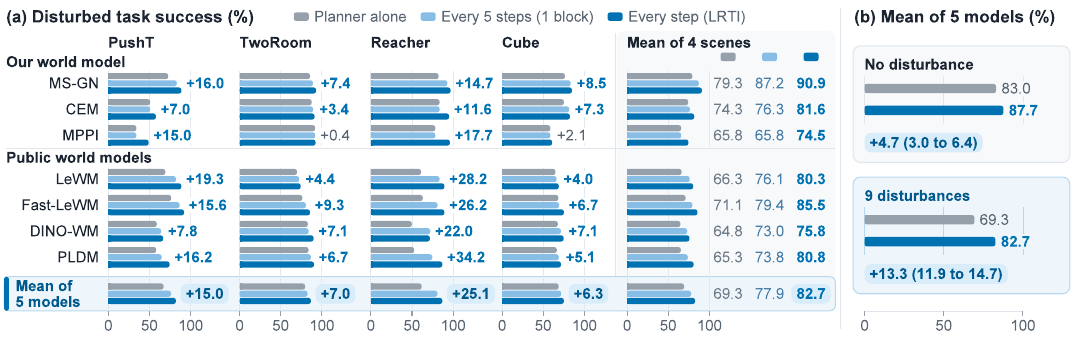}%
\caption{\textbf{H1: LRTI helps existing planners.} (a) Success under the 9 disturbances of each planner alone, corrected every 5 steps and at every step (LRTI). Numbers: every step minus alone. Mean of 4 scenes: planner alone $\to$ every 5 steps $\to$ LRTI. On our model, CEM (PushT, Reacher) and MPPI search every block: their middle bar repeats the planner alone. Bottom row: mean of the 5 world models, ours with MS-GN. (b) The same mean without and with disturbances. Gain in points, 95\% interval in parentheses. Bold blue gain: significant. Our model: 5 seeds.}
\label{fig:plug}
\end{figure*}
\subsection{Our world model}
\label{sec:model}
\looseness=-1 Only the predictor differs from LeWM~\cite{maes2026leworldmodel}: our encoders are trained as in LeWM and frozen (Cube: LeWM's released encoder). Where LeWM's transformer outputs the next latent, our MLP outputs the change of the latest latent, trained by the squared error of its rollouts. On training tasks of three scenes it gave our planner higher success than a retrained transformer.

\section{Experiments}
\label{sec:exp}
\looseness=-1 \textit{Tasks.} Each task gives a start and a goal image in one of four simulated scenes: PushT (pushing a T block~\cite{chi2023diffusionpolicy}), TwoRoom (navigation~\cite{sobal2025rewardfree}), Reacher (a two-link arm~\cite{tassa2018dmcontrol}) and Cube (pick and place~\cite{park2025ogbench}). Every system runs LeWM's 50 evaluation tasks per scene (seed 42) in stable-worldmodel~\cite{maes2026stableworldmodel}. On separate training tasks, the best of 5 values gives $\alpha=0.03$ for PushT, TwoRoom and Reacher together and $\alpha=0$ for Cube.

\looseness=-1 \textit{Disturbances.} Besides undisturbed runs, we use 9 disturbances, 3 kinds at 3 strengths each. (i)~\emph{Action noise}: Gaussian noise on every executed action, with a standard deviation of 2, 5 or 10\% of the action range. (ii)~\emph{Pushes}: every 10 steps from a random first step, a push in a random direction, which is a velocity jump of the T block or the cube, a joint impulse in Reacher and a displacement of the agent in TwoRoom. (iii)~\emph{Constant action bias}: one offset added to every executed action, in a random direction per task, unknown to planner and model. The bias strengths are chosen per scene on training tasks without feedback, aiming at about 75\%, 50\% and 25\% of the undisturbed success. Compared systems share start states, goal states and disturbance draws.

\looseness=-1 \textit{Metrics.} \emph{Success} is the percentage of tasks in which the goal test of LeWM's protocol~\cite{maes2026leworldmodel} holds within 50 steps. It is applied at steps 1 to 50. All rows but LeWM's, which follow its release, also count the success flag that the environment records at reset. In the episodes with a step-by-step record, this changes no result. \emph{Undisturbed success} uses no disturbance, and \emph{disturbed success} is the mean over the 9 disturbances, each weighted equally. We count model calls for search and correction alike: one call predicts one block for one candidate plan.

\looseness=-1 \textit{Statistics.} Each success rate averages over tasks, the conditions it covers and training seeds: 5 for our model and 1 released checkpoint per public model and scene (PLDM, and DINO-WM in Reacher: seed 0 of the SMWM release~\cite{ivashkov2026smwm}). 95\% intervals come from a bootstrap over tasks that keeps the conditions, seeds and systems of a task together, and a difference is significant when its interval excludes zero. Except where stated, the simulator waits for every decision.

\begin{table}[t]
\caption{Success (\%) of the complete systems evaluated by us}
\label{tab:main}
\centering\footnotesize
\setlength{\tabcolsep}{3.0pt}
\begin{tabular}{@{}l*{8}{c}@{}}
\toprule
 & \multicolumn{2}{c}{PushT} & \multicolumn{2}{c}{TwoRoom} & \multicolumn{2}{c}{Reacher} & \multicolumn{2}{c}{Cube} \\
\cmidrule(lr){2-3}\cmidrule(lr){4-5}\cmidrule(lr){6-7}\cmidrule(lr){8-9}
System & Nom. & Dist. & Nom. & Dist. & Nom. & Dist. & Nom. & Dist. \\
\midrule
LeWM + CEM & 86.0 & 69.3 & 84.0 & 69.8 & 86.0 & 61.1 & 70.0 & 64.9 \\
Fast-LeWM & \textbf{96.0} & 76.4 & 92.0 & 76.2 & 80.0 & 63.1 & 74.0 & 68.4 \\
DINO-WM + CEM & 72.0 & 58.9 & \textbf{100.0} & 82.9 & 58.0 & 49.8 & 76.0 & 67.8 \\
PLDM + CEM & 72.0 & 58.2 & \textbf{100.0} & 83.8 & 62.0 & 52.7 & 78.0 & 66.4 \\
\rowcolor[HTML]{EEF6FC} GN-LRTI (ours) & 93.2 & \textbf{88.8} & 99.2 & \textbf{93.0} & \textbf{100.0} & \textbf{97.0} & \textbf{87.2} & \textbf{84.9} \\
\bottomrule
\end{tabular}

\par\vspace{1.5pt}{Nom.: undisturbed. Dist.: mean over the 9 disturbances. Bold: best of a column or within 0.5 of it. Published nominal rates lie within our exact binomial 95\% intervals except LeWM PushT (86 vs 96 published, 96 with its release's random-number order), Fast-LeWM TwoRoom (92 vs 98) and PLDM Cube (78 vs 56 on the 100 tasks of the SMWM release~\cite{ivashkov2026smwm}).\par}%
\end{table}
\subsection{H1: LRTI helps existing planners}
\label{sec:plug}
\looseness=-1 Fig.~\ref{fig:plug} adds the correction to each planner: MS-GN, CEM and MPPI on our model, and the released LeWM, Fast-LeWM, DINO-WM and PLDM~\cite{sobal2025rewardfree} models with their planners, PLDM with CEM. Averaged over the four scenes and the five world models, with MS-GN for ours, disturbed success rises from 69\% to 83\%. LRTI raises the four-scene mean significantly for all 7 pairs of model and planner, by 7 to 16 points. In the five-model mean the gains are largest in Reacher and PushT and smaller in TwoRoom and Cube. In these two scenes MPPI on our model gains at most 2.1 points, not significantly (Fig.~\ref{fig:plug}a). In all four scenes, our planner with LRTI also reaches the goal earlier under noise and pushes and spends more of the 50 steps at the goal (not shown). The five-model mean also rises significantly without disturbances, from 83\% to 88\% (Fig.~\ref{fig:plug}b).

\looseness=-1 \textit{Complete systems.} In Table~\ref{tab:main}, against the public systems without LRTI, GN-LRTI has the highest disturbed success in all four scenes, by 9 to 34 points.

\looseness=-1 \textit{Insight.} H1 is supported: a frozen model trained only for prediction can also supply useful feedback.

\begin{figure*}[t]
\centering
\begin{minipage}[t]{0.485\textwidth}
\centering
\includegraphics[width=\linewidth]{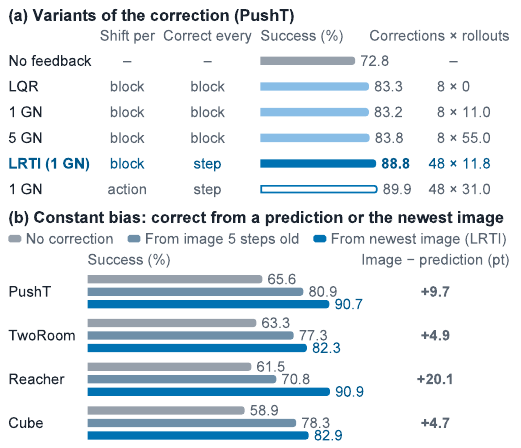}%
\caption{\textbf{H2: where the gain comes from.} (a) PushT, 9 disturbances. Bold: LRTI, significantly above the rows corrected every block (5 steps). Hollow: $+1.1$ points $[-1.9, 4.1]$ against LRTI, with 2.6 times its rollouts. (b) Constant bias: LRTI from the image five steps old rolled forward, or from the newest image. Bold difference: significant. Our model with MS-GN: 5 seeds.}
\label{fig:h2}
\end{minipage}\hfill
\begin{minipage}[t]{0.485\textwidth}
\centering
\includegraphics[width=\linewidth]{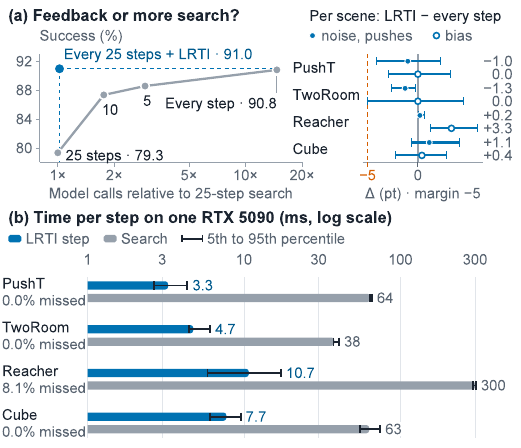}%
\caption{\textbf{H3: cheap feedback in place of expensive search.} (a) 4-scene mean under the 9 disturbances (curve), per-scene difference with 95\% interval (right, hollow: bias alone). (b) Median time of an LRTI step and a background search, and steps LRTI missed at 33\,ms (last action held, 2 steps per late LRTI step). Our model with MS-GN: (a) 5 seeds, (b) at least 17,500 steps per scene.}
\label{fig:h3}
\end{minipage}
\end{figure*}
\subsection{H2: Where the gain comes from}
\label{sec:cadence}
\looseness=-1 \textit{Against a correction once per block.} Fig.~\ref{fig:h2}a changes only the correction of MS-GN in PushT. Three corrections once per block reach 83\% to 84\%, against 72.8\% without feedback: linear-quadratic regulator (LQR) tracking gains on the latent error (computed with the plan), one Gauss--Newton iteration, and five iterations (not significantly above one). One iteration at every step reaches 88.8\%, significantly above all three, with 48 iterations per episode against 40 for five per block. In four-scene means, every step is also above every 5 steps for each system that has both (Fig.~\ref{fig:plug}a, right), and for our planner under the bias alone, with 87\% against 80\% (Fig.~\ref{fig:method}).

\looseness=-1 \textit{Against one shift per action.} A separate shift for every remaining action multiplies the unknowns of a full block by $b$: a step costs up to $bmK+6$ rollouts, on average 31.0 against 11.8 for LRTI. With all else equal this variant reaches 89.9\% (Fig.~\ref{fig:h2}a), 1.1 points above LRTI, which is not significant.

\looseness=-1 \textit{What the newest image adds.} From step 5 on, we replace LRTI's newest latent by a prediction from the measured history five steps earlier and the five actions commanded since, and change nothing else. In separate paired runs under the constant bias, success falls significantly in every scene, most in Reacher, from 90.9\% to 70.8\% (Fig.~\ref{fig:h2}b). Correcting from the prediction still gains 9 to 19 points over no correction, so it keeps about three fifths of the gain, 14.5 of 24.4 points in the four-scene mean, and the newest image adds the rest. %

\looseness=-1 \textit{Insight.} In PushT, LRTI beats five iterations once per block, and one shift per action adds rollouts but no significant gain. Under the bias, an older image costs LRTI 4.7 to 20.1 points.

\subsection{H3: Cheap feedback in place of expensive search}
\label{sec:h1}\label{sec:when}\label{sec:rfp}\label{sec:hold}\label{sec:delay}
\looseness=-1 In separate paired runs under the 9 disturbances, searching more often raises the four-scene mean from 79.3\% (every 25 steps) to 90.8\% (every step), each search planning to the next 25-step boundary, at 14.7 times the model calls (Fig.~\ref{fig:h3}a). With LRTI, the search every 25 steps reaches 91.0\% with only 2.2\% more calls. On one RTX~5090, the median LRTI step takes 3.3 to 10.7\,ms, encoding included, against 38 to 300\,ms for a search (Fig.~\ref{fig:h3}b). With the clock running during computation (all scenes except Cube, under noise and pushes, 2 seeds), searches that renew each plan before it ends reach 96.3\% with LRTI and 75.8\% without, and nonstop searches alone 66.7\%.

\looseness=-1 \textit{In each scene}, under noise and pushes and under the constant bias alone (Fig.~\ref{fig:h3}a, right), the sparse search with LRTI is at most 1.3 points lower than a search at every step. In 7 of these 8 cases the 95\% interval excludes a 5-point loss, our margin for H3. In TwoRoom under the bias the difference is 0.0 and the interval reaches $-5.1$ points: H3 is not supported there. LRTI is significantly lower only in TwoRoom under noise and pushes, by 1.3 points, and significantly higher in Reacher under the bias, by 3.3.

\looseness=-1 \textit{Insight.} At our search budget, per-step correction can replace a per-step search to the same boundary.

\section{Conclusion and Planned Tests}
\looseness=-1 In simulation, the tests so far largely support H1 to H3: a planner can cheaply react to every image between searches.

\begin{table}[!t]
\caption{Planned tests}
\label{tab:plan}
\centering\footnotesize
\setlength{\tabcolsep}{3.0pt}
\begin{tabular*}{\columnwidth}{@{\extracolsep{\fill}}llll@{}}
\toprule
 & Test & Tested so far & Planned \\
\midrule
H1 & With the clock running & 3 scenes, 2 seeds & 4 scenes, 5 seeds$^{\dagger}$ \\
 & On a real arm, 3 disturbances & none & 30 shared starts \\
\addlinespace
H2 & Six rows of Fig.~\ref{fig:h2}a & PushT only & 4 scenes, 5 seeds \\
 & Newest image (Fig.~\ref{fig:h2}b) & constant bias only & all 9 disturbances \\
\addlinespace
H3 & Per-step, always 25 steps ahead & none & added to Fig.~\ref{fig:h3}a \\
 & Nonstop searches & 3 scenes, 2 seeds & 4 scenes, 5 seeds$^{\dagger}$ \\
 & Nonstop, each cut to 33\,ms & none & 4 scenes, 5 seeds$^{\dagger}$ \\
\bottomrule
\end{tabular*}
\par\vspace{1.5pt}{$^{\dagger}$Clock running during computation: our model with MS-GN and CEM, the same 50 tasks, undisturbed and at the middle strength of each disturbance.}
\end{table}
\looseness=-1 \textit{Planned tests.} We keep H1 to H3 and complete the tests of Table~\ref{tab:plan} on shared checkpoints, tasks, GPU and success rule. H1 holds in a test with a significant disturbed gain and no significant undisturbed loss. We report each difference with its 95\% interval as a gain, a loss or no detectable difference.

\looseness=-1 \textit{H1 in real time and on a robot arm.} In the H1 test, the simulator waits for every decision, and no test uses hardware. We will repeat it on our model with the clock running during computation, extending the runs of this kind in Sec.~\ref{sec:rfp}.

\looseness=-1 On a real arm, our model trained on real-arm images will run a search every 25 steps alone and with LRTI from 30 starts, each with no disturbance, software noise, software bias and a software push of the arm. A trial succeeds within tolerance by step 50. H1 is tested on 30 undisturbed and 90 disturbed pairs.

\looseness=-1 \textit{H2 in all four scenes.} In PushT the 95\% interval allows LRTI to lose up to 4.1 points against one shift per action. H2 holds if, in the four-scene mean, LRTI stays significantly above five iterations once per block and its 95\% interval against one shift per action excludes a \mbox{5-point} loss.

\looseness=-1 \textit{H3 against stronger searches.} Fig.~\ref{fig:h3}a will add a search at every step that always plans 25 steps ahead, not only to the next 25-step boundary. With the clock running, a search takes longer than a step (Fig.~\ref{fig:h3}b), so we will also compare LRTI with nonstop searches, each step using the newest finished plan, and with the same searches cut to fit in one 33\,ms step. H3 holds wherever the 95\% interval excludes a 5-point loss.

\looseness=-1 Code, models and tasks will be released. %

\bibliographystyle{plainnat}
\bibliography{references}
\end{document}